\documentclass[10pt]{article}

\usepackage{arxiv}              % To produce the CAMERA-READY version
\usepackage{circuitikz}
\usepackage{graphicx}
\usepackage{subcaption}
\usepackage{multirow}

\newcommand{\ignore}[1]{}
\def\P{{\sf{Bpp}}}
\def\N{{\sf{Nauc}}}
\def\B{{\sf{Bauc}}}
\def\S{{\sf{Sproto}}}
\def\V{{\sf{Visc}}}
\definecolor{wacvblue}{rgb}{0.21,0.49,0.74}
\usepackage[pagebackref,breaklinks,colorlinks,allcolors=wacvblue]{hyperref}
\usepackage{cleveref}
\title{Picture Book for Visual Representation Models}

\author{Raghavendra Singh\\
BITS Pilani\\
Pilani, India\\
{\tt\small raghavendra.singh@bits-pilani.ac.in}
}

\begin{document}
\maketitle

\begin{abstract}
What would a picture book for an AI model that has learned powerful visual representations look like? In other words, can we identify a small set of images that serve as effective exemplars? We propose a novel measure of exemplar quality based on representation sensitivity to controlled image distortions. Specifically, we characterize an image by the change in its representation under progressively increasing Gaussian noise and blur, and identify images whose representations remain stable under these perturbations as iconic exemplars. We show that these representation-stable images provide effective class prototypes for nearest-prototype classification, and, importantly, that prototypes constructed from them transfer better to images outside the training distribution. Our results suggest that the most useful visual exemplars are not simply those that are closest to a class centroid or visually simplest, but those whose semantic representations remain stable as visual information is progressively corrupted or removed.

\end{abstract}
    
\section{Introduction}
\label{sec:intro}
\begin{figure}[!t]
\centering
\rotatebox{0}{
\resizebox{0.6\textwidth}{!}{%
\begin{circuitikz}
\tikzstyle{every node}=[font=\fontsize{11.9pt}{15.5pt}\selectfont]
\draw [-{Stealth[scale=1.5]}, ] (3.75,6.125) -- (5,6.125);
\draw  (7,6.125) -- (11.125,6.125);
\draw  (6.875,6.125) -- (6.184,7.076) -- (5.066,6.713) -- (5.066,5.537) -- (6.184,5.174) -- cycle node[ inner xsep=0.080cm, inner ysep=0.085cm, rounded corners=0.020cm, font=\fontsize{10.2pt}{13.3pt}\selectfont] at (5.875,6.125) {F.E.} ;
\node (tikzmaker) [shift={(0, -0.0625)}] at (3.875,9.25) {\includegraphics[width=0cm]{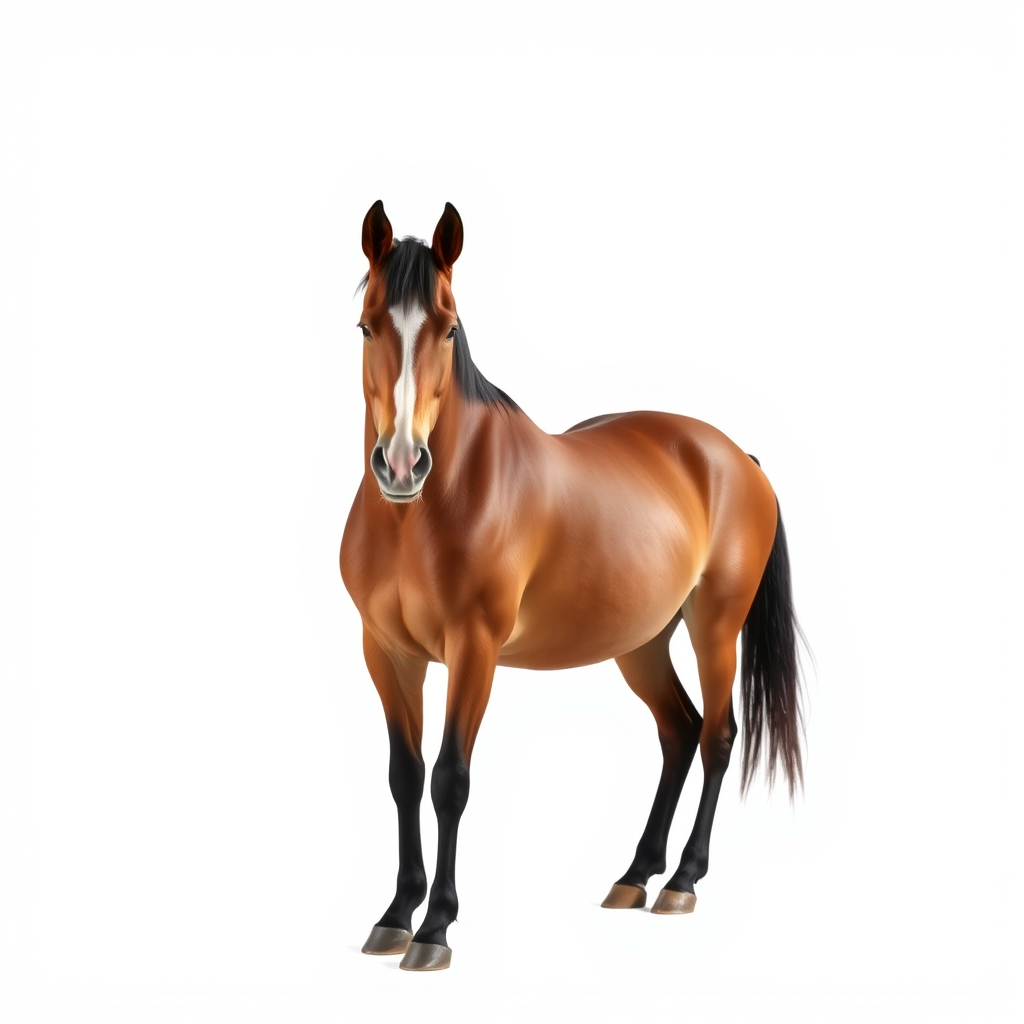}};
\node (tikzmaker) [shift={(0, -0.0625)}] at (3.125,6.25) {\includegraphics[width=0cm]{horse.png}};
\node (tikzmaker) [shift={(0, -0.0625)}] at (24.25,-2) {\includegraphics[width=0cm]{horse.png}};
\node (tikzmaker) [shift={(0, -0.0625)}] at (1.75,12.75) {\includegraphics[width=0cm]{horse.png}};
\node (tikzmaker) [shift={(0, -0.0625)}] at (1.75,12.75) {\includegraphics[width=0cm]{horse.png}};
\node (tikzmaker) [shift={(0, -0.0625)}] at (2.75,6) {\includegraphics[width=0cm]{horse.png}};
\node (tikzmaker) [shift={(0, -0.0625)}] at (2.75,6) {\includegraphics[width=0cm]{horse.png}};
\node (tikzmaker) [shift={(0, -0.0625)}] at (2.75,6) {\includegraphics[width=0cm]{horse.png}};
\node (tikzmaker) [shift={(0, -0.0625)}] at (2.375,10.375) {\includegraphics[width=0cm]{horse.png}};
\node (tikzmaker) [shift={(0, -0.0625)}] at (2.375,10.375) {\includegraphics[width=0cm]{horse.png}};
\node (tikzmaker) [shift={(0, -0.0625)}] at (2.375,10.375) {\includegraphics[width=0cm]{horse.png}};
\node (tikzmaker) [shift={(0, -0.0625)}] at (2.375,12) {\includegraphics[width=0cm]{horse.png}};
\node (tikzmaker) [shift={(0, -0.0625)}] at (3.375,12) {\includegraphics[width=0cm]{horse.png}};
\node (tikzmaker) [shift={(0, -0.0625)}] at (3.125,11.125) {\includegraphics[width=0cm]{horse.png}};
\node (tikzmaker) [shift={(0, -0.0625)}] at (1.25,13.5) {\includegraphics[width=0cm]{horse.png}};
\node (tikzmaker) [shift={(0.9375, -0.9375)}] at (2.125,7) {\includegraphics[width=1.875cm]{horse.png}};
\node (tikzmaker) [shift={(0, -0.0625)}] at (4.375,1.5) {\includegraphics[width=0cm]{horse.png}};
\node (tikzmaker) [shift={(0, --0.0625)}] at (3.125,6) {\includegraphics[width=0cm]{horse.png}};
\node (tikzmaker) [shift={(0, -0.0625)}] at (4.625,3.125) {\includegraphics[width=0cm]{horse.png}};
\draw  (3.125,8.625) circle (0.625cm);
\draw  (3.125,1.125) circle (0.625cm);
\draw  (3.125,3.625) circle (0.625cm);
\draw  (3.125,14.875) circle (0.625cm);
\draw  (3.125,11.125) circle (0.625cm);
\draw  (3.125,-2.625) circle (0.625cm);
\node (tikzmaker) [shift={(0.625, -0.625)}] at (5,-2) {\includegraphics[width=1.375cm]{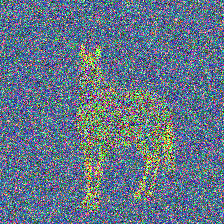}};
\node (tikzmaker) [shift={(-0.125, --0.125)}] at (5.5,-3.125) {\includegraphics[width=-0.25cm]{horse.png}};
\node (tikzmaker) [shift={(-0.1875, --0.1875)}] at (5.875,-3.25) {\includegraphics[width=-0.375cm]{horse.png}};
\node (tikzmaker) [shift={(0, -0.0625)}] at (6,-3.375) {\includegraphics[width=0cm]{horse.png}};
\node (tikzmaker) [shift={(0, -0.0625)}] at (6.125,-3) {\includegraphics[width=0cm]{horse.png}};
\node (tikzmaker) [shift={(0, -0.0625)}] at (6.375,-3.375) {\includegraphics[width=0cm]{horse.png}};
\node (tikzmaker) [shift={(0.625, -0.625)}] at (5,1.75) {\includegraphics[width=1.375cm]{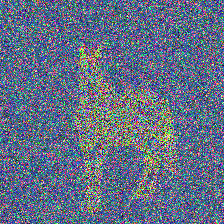}};
\node (tikzmaker) [shift={(0, -0.0625)}] at (11.25,0.625) {\includegraphics[width=0cm]{horse.png}};
\node (tikzmaker) [shift={(0.6875, -0.6875)}] at (5,4.25) {\includegraphics[width=1.375cm]{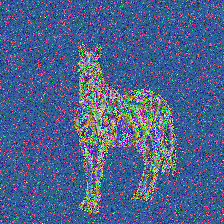}};
\node (tikzmaker) [shift={(0, -0.0625)}] at (12.25,3.5) {\includegraphics[width=0cm]{horse.png}};
\node (tikzmaker) [shift={(0, -0.0625)}] at (5.625,-2.75) {\includegraphics[width=0cm]{horse.png}};
\node (tikzmaker) [shift={(0, -0.0625)}] at (6.25,-2.5) {\includegraphics[width=0cm]{horse.png}};
\node (tikzmaker) [shift={(0, -0.0625)}] at (5.625,-3.25) {\includegraphics[width=0cm]{horse.png}};
\node (tikzmaker) [shift={(0.625, -0.625)}] at (5,15.5) {\includegraphics[width=1.375cm]{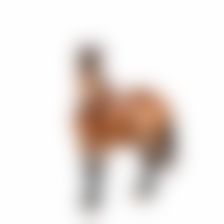}};
\node (tikzmaker) [shift={(0.625, -0.625)}] at (5,11.75) {\includegraphics[width=1.375cm]{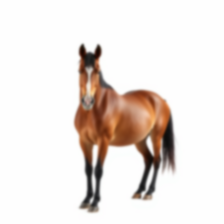}};
\node (tikzmaker) [shift={(0, -0.0625)}] at (8.5,9) {\includegraphics[width=0cm]{horse.png}};
\node (tikzmaker) [shift={(0, -0.0625)}] at (5.75,10.75) {\includegraphics[width=0cm]{horse.png}};
\node (tikzmaker) [shift={(0.625, -0.625)}] at (5,9.375) {\includegraphics[width=1.375cm]{blur1.png}};
\node (tikzmaker) [shift={(0, -0.0625)}] at (5.875,8.5) {\includegraphics[width=0cm]{horse.png}};
\node (tikzmaker) [shift={(-0.0625, --0.0625)}] at (5.875,8.625) {\includegraphics[width=-0.125cm]{horse.png}};
\draw  (9.25,8.625) -- (8.559,9.576) -- (7.441,9.213) -- (7.441,8.037) -- (8.559,7.674) -- cycle node[ inner xsep=0.080cm, inner ysep=0.085cm, rounded corners=0.020cm, font=\fontsize{10.2pt}{13.3pt}\selectfont] at (8.25,8.625) {F.E.} ;
\draw  (9.25,11.125) -- (8.559,12.076) -- (7.441,11.713) -- (7.441,10.537) -- (8.559,10.174) -- cycle node[ inner xsep=0.080cm, inner ysep=0.085cm, rounded corners=0.020cm, font=\fontsize{10.2pt}{13.3pt}\selectfont] at (8.25,11.125) {F.E.} ;
\draw  (9.25,14.875) -- (8.559,15.826) -- (7.441,15.463) -- (7.441,14.287) -- (8.559,13.924) -- cycle node[ inner xsep=0.080cm, inner ysep=0.085cm, rounded corners=0.020cm, font=\fontsize{10.2pt}{13.3pt}\selectfont] at (8.375,14.875) {F.E.} ;
\draw  (9.25,3.625) -- (8.559,4.576) -- (7.441,4.213) -- (7.441,3.037) -- (8.559,2.674) -- cycle node[ inner xsep=0.080cm, inner ysep=0.085cm, rounded corners=0.020cm, font=\fontsize{10.2pt}{13.3pt}\selectfont] at (8.25,3.625) {F.E.} ;
\draw  (9.25,1.125) -- (8.559,2.076) -- (7.441,1.713) -- (7.441,0.537) -- (8.559,0.174) -- cycle node[ inner xsep=0.080cm, inner ysep=0.085cm, rounded corners=0.020cm, font=\fontsize{10.2pt}{13.3pt}\selectfont] at (8.375,1.125) {F.E.} ;
\draw  (9.25,-2.625) -- (8.559,-1.674) -- (7.441,-2.037) -- (7.441,-3.213) -- (8.559,-3.576) -- cycle node[ inner xsep=0.080cm, inner ysep=0.085cm, rounded corners=0.020cm, font=\fontsize{10.2pt}{13.3pt}\selectfont] at (8.375,-2.625) {F.E.} ;
\draw [-{Stealth[scale=1.5]}, ] (6.25,14.875) -- (7.5,14.875);
\draw [-{Stealth[scale=1.5]}, ] (9.5,14.875) -- (12.375,14.875);
\draw [-{Stealth[scale=1.5]}, ] (6.125,11.125) -- (7.375,11.125);
\draw [-{Stealth[scale=1.5]}, ] (3.875,11.125) -- (5.125,11.125);
\draw [-{Stealth[scale=1.5]}, ] (3.875,14.875) -- (5.125,14.875);
\draw [-{Stealth[scale=1.5]}, ] (3.875,8.75) -- (5.125,8.75);
\draw [-{Stealth[scale=1.5]}, ] (6.25,8.625) -- (7.5,8.625);
\draw [-{Stealth[scale=1.5]}, ] (3.75,3.625) -- (5,3.625);
\draw [-{Stealth[scale=1.5]}, ] (3.75,1.125) -- (5,1.125);
\draw [-{Stealth[scale=1.5]}, ] (6.25,3.625) -- (7.5,3.625);
\draw [-{Stealth[scale=1.5]}, ] (3.75,-2.625) -- (5,-2.625);
\draw [-{Stealth[scale=1.5]}, ] (6.25,-2.625) -- (7.5,-2.625);
\draw [-{Stealth[scale=1.5]}, ] (6.375,1.125) -- (7.625,1.125);
\draw [short] (11.25,14.75) -- (11.25,-2.625);
\draw [short] (14.875,-2.25) -- (14.875,-2.25);
\draw [short] (10.375,14.875) -- (10.375,14.875);
\draw [short] (14.625,13.625) -- (14.625,13.625);
\draw [short] (10.5,14.875) -- (10.5,14.875);
\draw [-{Stealth[scale=1.5]}, ] (9.25,11.125) -- (12.125,11.125);
\draw [-{Stealth[scale=1.5]}, ] (9.375,8.625) -- (12.25,8.625);
\draw [-{Stealth[scale=1.5]}, ] (9.375,3.625) -- (12.25,3.625);
\draw [-{Stealth[scale=1.5]}, ] (9.5,1.125) -- (12.375,1.125);
\draw [-{Stealth[scale=1.5]}, ] (9.375,-2.625) -- (12.25,-2.625);
\node [font=\fontsize{11.9pt}{15.5pt}\selectfont, inner xsep=0.080cm, inner ysep=0.085cm, rounded corners=0.020cm] at (10.25,6.5) {$f_0$};
\node [font=\fontsize{11.9pt}{15.5pt}\selectfont, inner xsep=0.080cm, inner ysep=0.085cm, rounded corners=0.020cm] at (10.625,15.25) {$\hat{f}_N$};
\node [font=\fontsize{11.9pt}{15.5pt}\selectfont, inner xsep=0.080cm, inner ysep=0.085cm, rounded corners=0.020cm] at (10.5,11.5) {$\hat{f}_2$};
\node [font=\fontsize{11.9pt}{15.5pt}\selectfont, inner xsep=0.080cm, inner ysep=0.085cm, rounded corners=0.020cm] at (10.625,9) {$\hat{f}_1$};
\node [font=\fontsize{11.9pt}{15.5pt}\selectfont, inner xsep=0.080cm, inner ysep=0.085cm, rounded corners=0.020cm] at (10.5,4) {$\tilde{f}_1$};
\node [font=\fontsize{11.9pt}{15.5pt}\selectfont, inner xsep=0.080cm, inner ysep=0.085cm, rounded corners=0.020cm] at (10.75,1.5) {$\tilde{f}_2$};
\node [font=\fontsize{11.9pt}{15.5pt}\selectfont, inner xsep=0.080cm, inner ysep=0.085cm, rounded corners=0.020cm] at (10.625,-2.125) {$\tilde{f}_M$};
\node [font=\fontsize{11.9pt}{15.5pt}\selectfont, inner xsep=0.080cm, inner ysep=0.085cm, rounded corners=0.020cm] at (13.625,14.875) {$d(\hat{f}_N,f_0)$};
\node [font=\fontsize{11.9pt}{15.5pt}\selectfont, inner xsep=0.080cm, inner ysep=0.085cm, rounded corners=0.020cm] at (13.375,11.125) {$d(\hat{f}_N,f_0)$};
\node [font=\fontsize{11.9pt}{15.5pt}\selectfont, inner xsep=0.080cm, inner ysep=0.085cm, rounded corners=0.020cm] at (13.5,8.625) {$d(\hat{f}_1,f_0)$};
\node [font=\fontsize{11.9pt}{15.5pt}\selectfont, inner xsep=0.080cm, inner ysep=0.085cm, rounded corners=0.020cm] at (13.75,3.625) {$d(\tilde{f}_1,f_0)$};
\node [font=\fontsize{11.9pt}{15.5pt}\selectfont, inner xsep=0.080cm, inner ysep=0.085cm, rounded corners=0.020cm] at (13.75,1.125) {$d(\tilde{f}_2,f_0)$};
\node [font=\fontsize{11.9pt}{15.5pt}\selectfont, inner xsep=0.080cm, inner ysep=0.085cm, rounded corners=0.020cm] at (13.625,-2.625) {$d(\tilde{f}_N,f_0)$};
\draw [{Stealth[open,scale=1.5]}-, short] (16.25,3) -- (16.25,-0.75);
\draw [-{Stealth[open,scale=1.5]}, short] (16.25,-0.75) -- (20,-0.75);
\node [font=\fontsize{11.9pt}{15.5pt}\selectfont, inner xsep=0.080cm, inner ysep=0.085cm, rounded corners=0.000cm] at (19.75,-1) {$\epsilon$};
\node [font=\fontsize{11.9pt}{15.5pt}\selectfont, inner xsep=0.080cm, inner ysep=0.085cm, rounded corners=0.000cm] at (16,2.875) {$d$};
\draw  (16.5,0.25) -- (17,1.5) -- (17.875,2.125) -- (18.5,2.5) -- (19.25,2.625) -- (19.5,2.75);
\draw [ color={rgb,255:red,240; green,22; blue,8}, draw opacity=1, line width=1.1pt, short] (16.5,0.375) -- (16.5,-0.75);
\draw [ color={rgb,255:red,237; green,7; blue,7}, draw opacity=1, line width=1.1pt, short] (19.5,2.75) -- (19.5,-0.75);
\draw [line width=1.2pt, short] (19.5,0.5) -- (19.5,0.5);
\node [font=\fontsize{11.9pt}{15.5pt}\selectfont, inner xsep=0.080cm, inner ysep=0.085cm, rounded corners=0.020cm] at (18,0.125) {\textbf{Noise AUC}};
\draw [{Stealth[open,scale=1.5]}-, short] (16.25,14.25) -- (16.25,10.5);
\draw [-{Stealth[open,scale=1.5]}, short] (16.25,10.5) -- (20,10.5);
\node [font=\fontsize{11.9pt}{15.5pt}\selectfont, inner xsep=0.080cm, inner ysep=0.085cm, rounded corners=0.000cm] at (19.75,10.25) {$\sigma$};
\node [font=\fontsize{11.9pt}{15.5pt}\selectfont, inner xsep=0.080cm, inner ysep=0.085cm, rounded corners=0.000cm] at (16,14.125) {$d$};
\draw [ color={rgb,255:red,240; green,22; blue,8}, draw opacity=1, line width=1.1pt, short] (16.5,12.125) -- (16.5,10.5);
\draw [ color={rgb,255:red,237; green,7; blue,7}, draw opacity=1, line width=1.1pt, short] (19.625,12.875) -- (19.625,10.5);
\draw [line width=1.2pt, short] (19.5,11.75) -- (19.5,11.75);
\node [font=\fontsize{11.9pt}{15.5pt}\selectfont, inner xsep=0.080cm, inner ysep=0.085cm, rounded corners=0.020cm] at (18,11.375) {\textbf{Blur AUC}};
\draw [ line width=1.2pt ] (19.5,13.375) -- (19.5,13.375);
\draw [ line width=1.2pt ] (21.5,12) -- (21.5,12);
\draw [ line width=1.2pt ] (21.5,12) -- (21.5,12);
\draw [ line width=1.2pt ] (16.5,12.125) -- (17,12.5) -- (17.75,12.75) -- (18.375,12.875) -- (19.375,12.875) -- (19.625,12.875);
\node [font=\fontsize{11.9pt}{15.5pt}\selectfont, inner xsep=0.080cm, inner ysep=0.085cm, rounded corners=0.020cm] at (3.125,14.875) {$*\sigma_N$};
\node [font=\fontsize{11.9pt}{15.5pt}\selectfont, inner xsep=0.080cm, inner ysep=0.085cm, rounded corners=0.020cm] at (3.125,11.125) {$*\sigma_2$};
\node [font=\fontsize{11.9pt}{15.5pt}\selectfont, inner xsep=0.080cm, inner ysep=0.085cm, rounded corners=0.020cm] at (3.125,8.625) {$*\sigma_1$};
\draw [line width=1.2pt, dotted] (3,13.625) -- (3.125,13.625);
\draw [line width=1.2pt, dotted] (3,14) -- (3,14);
\draw [line width=1.2pt, short] (3.125,6.75) -- (3.125,7.875);
\draw [line width=1.2pt, short] (3.125,9.375) -- (3.125,10.375);
\draw [line width=1.2pt, short] (3.125,11.875) -- (3.125,14.125);
\draw [line width=1.2pt, short] (3.125,4.375) -- (3.125,5.5);
\draw [line width=1.2pt, short] (3.125,1.875) -- (3.125,2.875);
\draw [line width=1.2pt, short] (3.125,-1.875) -- (3.125,0.375);
\node [font=\fontsize{11.9pt}{15.5pt}\selectfont, inner xsep=0.080cm, inner ysep=0.085cm, rounded corners=0.020cm] at (3.125,3.625) {$+\epsilon_1$};
\node [font=\fontsize{11.9pt}{15.5pt}\selectfont, inner xsep=0.080cm, inner ysep=0.085cm, rounded corners=0.020cm] at (3.125,1.125) {$+\epsilon_2$};
\node [font=\fontsize{11.9pt}{15.5pt}\selectfont, inner xsep=0.080cm, inner ysep=0.085cm, rounded corners=0.020cm] at (3.125,-2.625) {$+\epsilon_M$};
\end{circuitikz}
}
}%
\caption{\textbf{System diagram for estimating representation sensitivity to blur and noise.}
Given an input image $x$, a feature extractor (F.E.) produces its reference representation $f_0$.
For the blur branch, the image is progressively convolved with Gaussian kernels of increasing standard deviation $\sigma$, producing blurred images and corresponding representations $\hat{f}_i$.
Their distances from the reference representation, $d(\hat{f}_i,f_0)$, are evaluated over the blur-strength range, and the resulting sensitivity curve is integrated to obtain the area under the ''blurred`` distances curve, {\B}, score.
For the noise branch, independent realizations of additive white Gaussian noise $\epsilon_i$ are applied to the input at increasing noise levels, producing representations $\tilde{f}_i$.
The distances $d(\tilde{f}_i,f_0)$ are averaged over noise realizations and similarly integrated over the noise-strength range to obtain the area under noisy distances curve, {\N}, score.
}
\label{fig:sd}
\end{figure}

Infants acquire visual categories from remarkably few examples. An important part of this process occurs after infants have already developed rich perceptual and conceptual representations through embodied interaction with the visual world~\cite{cleharsmi2017,Smith2018TheDevelopingInfant}. At this stage, picture books provide a particularly simple interface for associating semantic labels with existing representations: objects are typically presented in an iconic form---clearly visible, fully depicted, and with limited contextual clutter. Such images can facilitate the association between a visual object and its semantic label~\cite{Gan2008TransferChild}.
%Infants can subsequently recognize the same objects across changes inviewpoint, appearance, and context. 

The remarkable data efficiency of this process stands in contrast to the large quantities of data typically required by modern vision models~\cite{smith2024can,simeoni2025dinov3}. This observation raises a question about the role of the images themselves. Especially if a learner already possesses a useful representation of the visual world, \emph{which images are most effective for teaching it a
new visual category?} In other words, what would a picture book for a learner with an existing visual representation contain?

The answer appears intuitive for humans,  ``iconic'' images, that  may also be easier for the human visual system to process, ~\cite{rosenholtz2007measuring}. For machines, modern self-supervised vision models, such as DINO~\cite{caron2021emerging}, provide a natural setting in which to study this question.  These models and infants that learn from picture book can  be viewed as being at an analogous computational stage of learning. A rich visual representation has already been formed, and the question is how efficiently a new visual concept can be associated with that representation.

%This notion has a useful parallel in natural language processing, where input-only properties such as sentence length and word rarity can serve as proxies for example difficulty~\cite{platanios2019competence}. 
%These observations motivate the search for image-level measures that can be computed without training a task-specific model and that capture properties relevant to the usefulness of an image as a visual exemplar
The intuition of iconic images relies on an important assumption. An iconic image can serve as a good exemplar only if the learner's representation is sufficiently invariant to the irrelevant ``stuff'' surrounding the object~\cite{caesar2018coco}. If the representation remains sensitive to background, texture, rendering, or other incidental image properties, simply presenting a visually simple image does not guarantee that it will produce a good semantic exemplar.
%Note that a pretrained representation model can be viewed as occupying a stage analogous to the human learner in the picture-book setting: much of the visual representation has already been formed, and the remaining problem is to identify images that efficiently communicate a semantic concept through that representation. 
%An iconic image can serve as a good exemplar only if the learner's representation is sufficiently invariant to the irrelevant ``stuff'' surrounding the object~\cite{caesar2018coco}. If the representation remains sensitive to background, texture, rendering, or other incidental properties, can a visually simple or canonical image constitute a good exemplar for that representation?
%that suppress some forms of nuisance variation while retaining semantically meaningful structure 
%this intuition relies on an important assumption.
Models such as DINO are trained to learn representations that suppress some forms of nuisance variation while retaining semantically meaningful structure.  However, these representations are not perfectly invariant. We find that even powerful pretrained representations can respond substantially differently to images that appear visually iconic, including clean picture-book images and synthetically generated iconic images. Moreover, the behavior of these models is not explained simply by conventional measures of human visual complexity such as~\cite{feng2023ic9600,yu2013image}. An image that is iconic to a human observer need not be iconic to a vision model.

This motivates a representation-centric view of exemplar quality. Rather than asking only whether an image looks simple, canonical, or typical, we ask whether the information that makes the image recognizable is persistent in the learned representation. An image whose representation remains stable when incidental visual information is progressively removed or corrupted is a natural candidate for an effective exemplar. This perspective also connects to the broader problem of data-efficient learning. Empirical studies show that test error in deep learning models often decreases according to a power law with dataset size, but such scaling is ultimately unsustainable~\cite{sorscher2022beyond}. Recent work suggests that more efficient
scaling can be achieved through careful selection of training examples~\cite{sorscher2022beyond}, motivating data-centric approaches such as dataset pruning~\cite{sorscher2022beyond} and non-uniform data mixing or curriculum strategies~\cite{wu2020curricula}. These approaches typically assign scores to individual examples according to their utility for a particular training objective. We instead ask a more fundamental question: \emph{what makes an image a good exemplar of a visual category, given an already learned visual representation?}

Our problem is  one of \emph{exemplar selection}, rather than few-shot learning. In few-shot learning, a model is given a small number of labeled examples and the objective is to learn or adapt a classifier from those examples. We consider the complementary problem: given a larger pool of labeled images and a fixed pretrained representation, which small subset of images should be retained as exemplars of each class? Once selected, these exemplars need not be used for further model training. They can, for example, simply be averaged in feature space to form a class prototype and used for nearest-prototype classification. Thus, our goal is not to develop a learner that can learn from a few examples, but to identify \emph{which few examples are worth having}.

In this work, we characterize exemplar quality through the sensitivity of a pretrained representation to controlled image distortions. We progressively add Gaussian noise and remove visual detail through blurring, and measure the resulting change in representation. Images whose representations remain stable under these perturbations provide representation-centric candidates for iconic exemplars. We combine these measures with supervised class prototypicality and use their Pareto frontier to select a small set of exemplars for each class. We show that the resulting exemplars form effective class prototypes for nearest-prototype classification and, importantly, transfer  to visually shifted data from subsets of ImageNet-A and ImageNet-R~\cite{Hendrycks_2021_CVPR}. These results suggest that a good picture book for a vision model should not merely contain visually simple or class-typical images, but images that are \emph{representative and stable in the model's learned representation}.

Our contributions are:
\begin{itemize}
    \item We formulate \emph{visual exemplar selection} as a problem
    distinct from few-shot learning: given a fixed pretrained visual
    representation and a pool of labeled images, we seek a small set of
    images that effectively represent each class, without requiring
    additional model training.
    
    \item We introduce Noise-AUC ({\N}) and Blur-AUC ({\B}), measures of representation
    sensitivity to progressively increasing Gaussian noise and blur,
    respectively. We show that these measures capture properties of
    images that are complementary to conventional measures of visual
    complexity and supervised class prototypicality.
    
    \item We combine representation stability with class
    prototypicality through a Pareto-based exemplar-selection criterion,
    and show that the resulting exemplars form effective class
    prototypes for nearest-prototype classification.
    
    \item We demonstrate that representation-aware exemplars transfer
    better across visual distributions, improving prototype-based
    classification on ImageNet-A and ImageNet-R when prototypes are
    selected entirely from Mini-ImageNet.
\end{itemize}

\section{Related Works}

Measures have been proposed to characterize the complexity of visual
scenes and human perceptual experience~\cite{kyle2023characterising,
shen2024simplicity, feng2023ic9600}. Image entropy is one of the most
widely used measures, with higher entropy generally associated with
greater visual complexity and clutter~\cite{rosenholtz2007measuring,
yu2013image}. Compression-based measures provide another way of
characterizing image complexity. For example, bits-per-pixel (BPP), a
measure of the number of bits required to losslessly encode an image,
has been used in out-of-distribution detection, where it has been shown
to correlate inversely with image likelihood~\cite{serra2019input}.
These measures provide useful image-level statistics, but do not account
for how a particular visual representation responds to the information
contained in an image.

Several works have explored connections between human visual development
and visual representation learning. Cai \emph{et al.}~\cite{Cai_2026_CVPR}
argue that the initially blurred and temporally continuous visual input
experienced by newborns may act as a functional scaffold, encouraging
the visual system to prioritize stable global properties such as shape
over high-frequency details. In parallel, self-supervised learning has
been shown to acquire high-level visual categories and powerful
representations directly from natural, unlabeled infant head-camera
video~\cite{orhan2020self}. These observations suggest that the nature
and temporal structure of visual input can play an important role in
determining which aspects of an image are retained in a learned
representation.

Our work is also related to data selection and prototype-based learning.
In supervised learning, a substantial body of work has investigated
selecting informative or representative training examples
~\cite{paul2021deep,sener2017active,Toneva2018AnES}. Such approaches
typically assign an example-level utility score based on its expected
contribution to model training or generalization. Prototypes, meanwhile,
have been studied extensively in metric and few-shot learning
~\cite{snell2017prototypical,PCL}, including approaches that identify or
generate representative examples for few-shot classification
~\cite{kim2019variational,Xu_2022_CVPR}. In contrast, we consider the
complementary problem of \emph{exemplar selection}: given a fixed,
pretrained representation and a pool of labeled images, which small
number of images should be selected to represent a class? The selected
images can subsequently be used without additional learning, for example
by averaging their representations to form a class prototype.

Finally, our approach is related to work studying the stability of visual
representations under image perturbations. Prior work has shown that
small visual perturbations can induce substantial changes in learned
representations~\cite{Zheng_2016_CVPR}. We turn this observation around:
rather than seeking to train a representation to be invariant to
perturbations, we use the \emph{degree of representation stability of an
individual image} as a criterion for selecting exemplars. Closely related
to our analysis, \cite{11324356} study latent-space stability of visual
encoders under Gaussian noise and blur. Their goal, however, is to
characterize encoder stability rather than to use image-level stability
to identify class exemplars. Similarly, Saikia \emph{et al.}~\cite{Saikia_2021_ICCV}
study the relationship between frequency content and robustness to common
corruptions through frequency-biased models, but do not use
frequency-dependent representation behavior for exemplar selection.
The influence of image backgrounds and contextual information
on learned visual representations has been extensively studied
~\cite{xiao2020noise,geirhos2020shortcut}. These works motivate our
interest in separating semantically relevant object information from
incidental visual context, while our focus is on identifying the images
whose learned representations are most stable when such information is
corrupted or removed.

\section{Method}
\label{sec:formatting}

In~\cref{fig:sd}, we illustrate the procedure for estimating
blur- and noise-based representation sensitivity. The metric $\B$
quantifies the sensitivity of the learned representation to the
progressive removal of image detail through blurring, while $\N$
quantifies its sensitivity to progressively increasing stochastic
corruption through Gaussian noise.

\begin{table}[!t]
    \centering
    \resizebox{0.5\textwidth}{!}{
    \begin{tabular}{rrrrrrrrr}
        {\S}&{\V}&{\P}&${\N}_l$&${\B}_l$&${\N}_s$&${\B}_s$&${\N}_r$&${\B}_r$\\

\hline
 1.00 &  0.04 &  0.03 &  0.30 &  0.18 &  0.07 & -0.01 &  0.01 &  0.05 \\
 0.04 &  1.00 &  0.36 & -0.10 &  0.21 & -0.14 &  0.33 & -0.13 &  0.35 \\
 0.03 &  0.36 &  1.00 & -0.03 &  0.19 & -0.09 &  0.20 & -0.17 &  0.26 \\
 0.30 & -0.10 & -0.03 &  1.00 &  0.49 &  0.66 &  0.21 &  0.43 &  0.15 \\
 0.18 &  0.21 &  0.19 &  0.49 &  1.00 &  0.37 &  0.69 &  0.14 &  0.48 \\
 0.07 & -0.14 & -0.09 &  0.66 &  0.37 &  1.00 &  0.36 &  0.63 &  0.15 \\
-0.01 &  0.33 &  0.20 &  0.21 &  0.69 &  0.36 &  1.00 &  0.17 &  0.59 \\
 0.01 & -0.13 & -0.17 &  0.43 &  0.14 &  0.63 &  0.17 &  1.00 &  0.18 \\
 0.05 &  0.35 &  0.26 &  0.15 &  0.48 &  0.15 &  0.59 &  0.18 &  1.00 \\

\hline
\end{tabular}
}
\caption{\textbf{Correlation between image complexity, prototypicality, and representation sensitivity scores on Mini-ImageNet.}
{\N} and {\B} are the representation sensitivity scores, computed using DINOv2-Large ($l$), DINOv2-Small ($s$), and ResNet-34 ($r$) models.
{\S} denotes the prototypicality score, defined as the distance of an image's DINOv2- feature from the mean feature of its supervised class.
{\V} denotes visual complexity measured by a trained deep network~\cite{feng2023ic9600}, while {\P} denotes image bits-per-pixel, computed using compressed file size, and image dimensions.
The table reports pairwise Pearson correlation coefficients between all scores.
}
    \label{tab:correlation}
\end{table}
In the remainder of this section, we analyze the properties of these
metrics. Unless otherwise stated, we use DINOv2~\cite{caron2021emerging}
as the representation model and images from the Mini-ImageNet
dataset~\cite{vinyals2016matching}\footnote{We use the original
higher-resolution images associated with the Mini-ImageNet dataset.}.
As a first sanity check, we examine the stability of the metrics to
changes in image composition. Specifically, we compute $\B$ and $\N$
after applying random crops to the input images. The resulting scores
remain highly correlated with those computed from the original images,
with a Pearson correlation of approximately $0.93$. This indicates that
the proposed measures are largely insensitive to moderate changes in
framing and are therefore properties of the image content rather than
the precise spatial crop.

Several observations emerge from the correlation analysis in~\cref{tab:correlation}. First, is that prototypicality {\S} is largely uncorrelated with  visual complexity metrics {\V} ($r=0.04$) and {\B} ($r=0.03$), confirming that semantic prototypicality is largely distinct from low-level image complexity. {\S}  shows a modest correlation with {\N}($r=0.30$), but negligible correlation with {\B}, and the correlation with {\N} is only for large model. This indicates that noise sensitivity captures information related to, but not equivalent to, class prototypicality. Second, visual complexity measures exhibit  moderate correlation  with {\B}, which is generally stronger than with {\N}, suggesting that sensitivity to image detail is related to, but not determined by, conventional measures of visual complexity. Third, {\N} is more consistent than {\B} across feature extractors. Overall, these results suggest that noise sensitivity is a relatively architecture-independent property, whereas blur sensitivity is more representation-dependent, and that neither measure is simply a proxy for visual complexity or prototypicality.
%{\N} is capturing a property of the image that is shared across representations, rather than simply measuring a particular architecture's feature geometry.

\begin{figure}
    \centering
    \includegraphics[width=\linewidth]{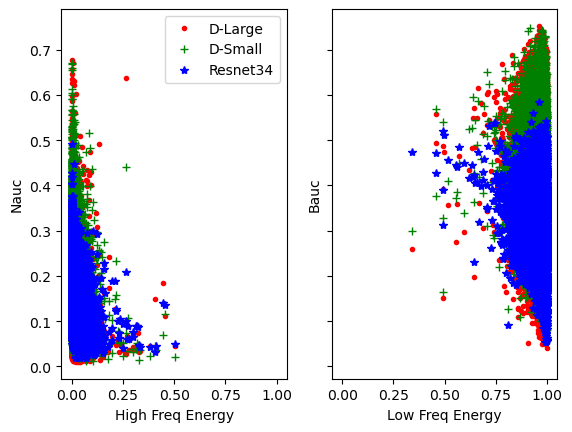}
    \caption{
\textbf{Representation sensitivity versus image frequency content on Mini-ImageNet.}
For an image $x$, we obtain a low-pass image
$x_{\mathrm{LP}} = G_{\sigma_f} * x$ using Gaussian filtering and define the corresponding high-pass component as
$x_{\mathrm{HP}} = x-x_{\mathrm{LP}}$.
The \emph{High Freq Energy} is defined as
$E_{\mathrm{HF}}(x)=\|x_{\mathrm{HP}}\|_2^2/(\|x\|_2^2+\epsilon)$,
while \emph{Low Freq Energy} is defined as
$E_{\mathrm{LF}}(x)=\|x_{\mathrm{LP}}\|_2^2/(\|x\|_2^2+\epsilon)$.
The left panel plots {\N}  against high-frequency energy, while the right panel plots {\B} against low-frequency energy, for DINOv2-Large, DINOv2-Small, and ResNet-34 representations.
}
    \label{fig:aucvsfreq}
\end{figure}

In~\cref{fig:aucvsfreq}, the left panel shows a pronounced concentration of high {\N} values at low high-frequency energy, indicating that {\N} is not simply a measure of sensitivity to high-frequency image content. In fact, images dominated by low-frequency structure can exhibit substantial sensitivity to additive noise. In contrast, {\B} exhibits a substantially weaker and more distributed relationship with low-frequency energy: images with similar low-frequency energy can have markedly different {\B} values. This suggests that {\B} captures the extent to which the learned representation depends on image structure removed by blur, rather than simply measuring the amount of low-frequency content in the image. Overall, the weak correspondence between the AUC measures and their respective frequency-energy statistics indicates that {\N} and {\B} capture representation-level properties that are distinct from conventional measures of image frequency content.
\begin{figure*}
\begin{subfigure}[b]{0.499\textwidth}
    %\centering
    \includegraphics[width=\linewidth]{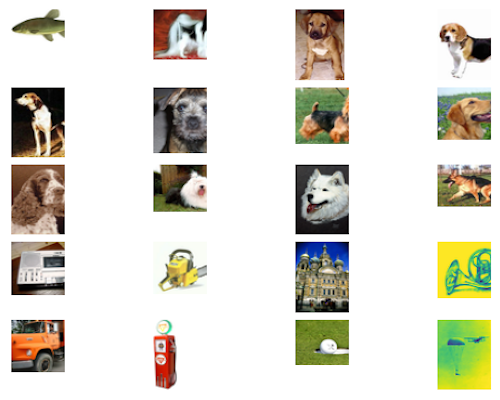}
    \caption{Low {\N}}
    %\label{fig:placeholder}
\end{subfigure}
%\hfill % Pushes line to the center
    {\color{gray}\vrule width 1pt} % The separator line (can omit \color{gray} if not using color packages)
    %\hfill % Pushes second image to the right
\begin{subfigure}[b]{0.499\textwidth}
    %\centering
    \includegraphics[width=\linewidth]{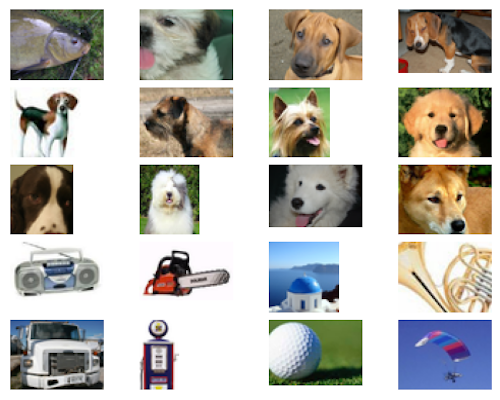}
    \caption{Low {\B}}
    %\label{fig:placeholder}
    \end{subfigure}
    %\hfill % Pushes line to the center
    %{\color{gray}\vrule width 1pt} % The separator line (can omit \color{gray} if not using color packages)
    %\hfill % Pushes second image to the right
    \vspace{0.1cm}
\begin{subfigure}[b]{0.499\textwidth}
    %\centering
    \includegraphics[width=\linewidth]{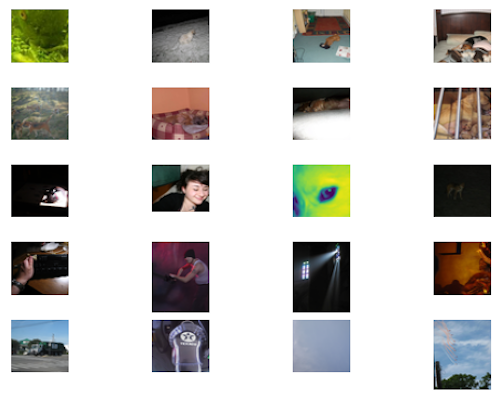}
    \caption{High {\N}}
    %\label{fig:placeholder}
    \end{subfigure}
    %\hfill % Pushes line to the center
    {\color{gray}\vrule width 1pt} % The separator line (can omit \color{gray} if not using color packages)
    %\hfill % Pushes second image to the right
\begin{subfigure}[b]{0.499\textwidth}
    %\centering
    \includegraphics[width=\linewidth]{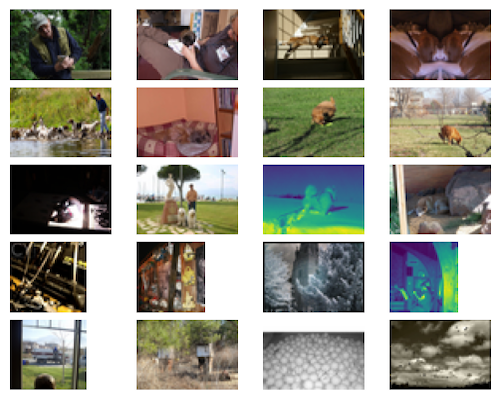}
    \caption{High {\B}}
    %\label{fig:placeholder}
    \end{subfigure}
       \vspace{0.1cm}
\begin{subfigure}[b]{0.499\textwidth}
    %\centering
    \includegraphics[width=\linewidth]{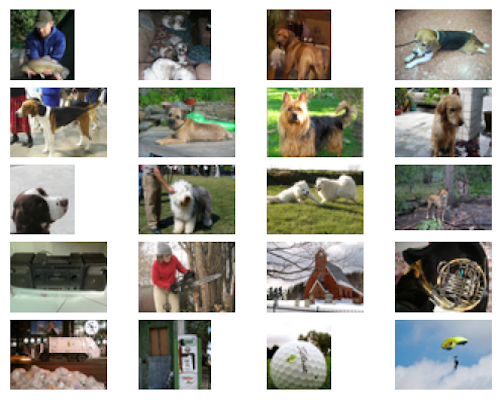}
    \caption{Low {\S}}
    %\label{fig:placeholder}
    \end{subfigure}
    %\hfill % Pushes line to the center
    {\color{gray}\vrule width 1pt} % The separator line (can omit \color{gray} if not using color packages)
    %\hfill % Pushes second image to the right
\begin{subfigure}[b]{0.499\textwidth}
    %\centering
    \includegraphics[width=\linewidth]{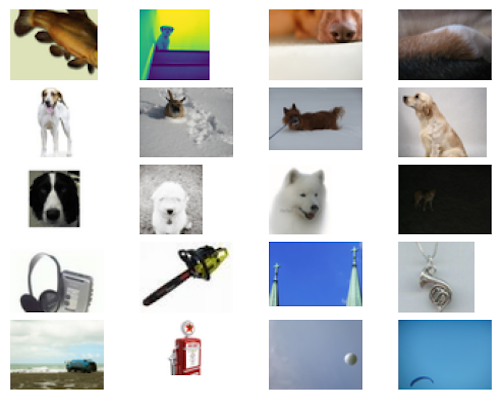}
    \caption{Low {\V}}
    %\label{fig:placeholder}
    \end{subfigure}
\caption{
\textbf{Images selected by representation sensitivity, prototypicality, and visual complexity.}
For each of the 20 classes in ImageNet-1k subsets Imagenette~\cite{Howard_Imagenette_2019} and ImageWoof~\cite{Howard_Imagewoof_2019}, we show images with the lowest and highest  {\N}, {\B}, most typical {\S}, and least complexity {\V}.  Similar figures are available for other datasets in supplementary materials.
}
\label{fig:HighestLowestPerClass}
\end{figure*}
In~\cref{fig:HighestLowestPerClass}, low-{\N} images generally contain clearly identifiable objects whose representations remain stable under increasing noise, whereas high-{\N} images more often contain clutter, unusual viewpoints, small objects, or ambiguous visual content. Similarly, low-\B images tend to preserve their representations despite the removal of fine spatial detail, while high-\B images more often appear to rely on texture, contextual information, or fine-grained structure.

The examples also reveal differences between representation-based and pixel-level measures. For the French horn and parachute classes, low-\N selects images that appear to be rendered in a non-standard or false-color space. Nevertheless, the object itself is clearly presented against relatively neutral ``stuff'', illustrating that \N can favor images with stable object representations even when their pixel appearance is atypical. In contrast, low-\V images primarily exhibit simple visual structure; in some cases, however, this simplicity comes at the expense of object information. For example, the parachute is barely visible in one of the low-\V examples, and several of the selected dog images have weak separabilty. Low-\S images, in contrast, are generally clearly separable and visually representative of their classes.

An interesting failure case is the second dog class shown in the top row. None of the selection criteria produces an unambiguously iconic example for this class. This may indicate that the underlying dataset contains no single image that simultaneously provides strong class typicality, visual simplicity, and representation stability. In this case, \S performs best because it selects the image that is most typical of the class distribution, even though that image may not be an especially strong ``iconic'' exemplar in an absolute sense. %This example highlights an important distinction between finding a good exemplar \emph{within a dataset} and determining whether the dataset itself contains a genuinely iconic representation of a class.

\begin{figure*}[htbp]
    \centering
    
    %%% --- ROW 1 --- %%%
    \begin{subfigure}[b]{0.22\textwidth}
        \centering
        \includegraphics[width=\textwidth]{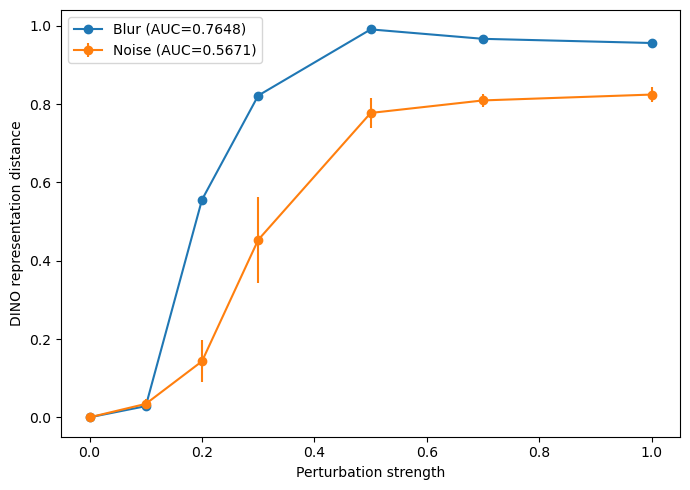}
        %\caption{{\B}, {\N} vs}
        \label{fig:1}
    \end{subfigure}
    \hfill
    \begin{subfigure}[b]{0.22\textwidth}
        \centering
        \includegraphics[width=\textwidth]{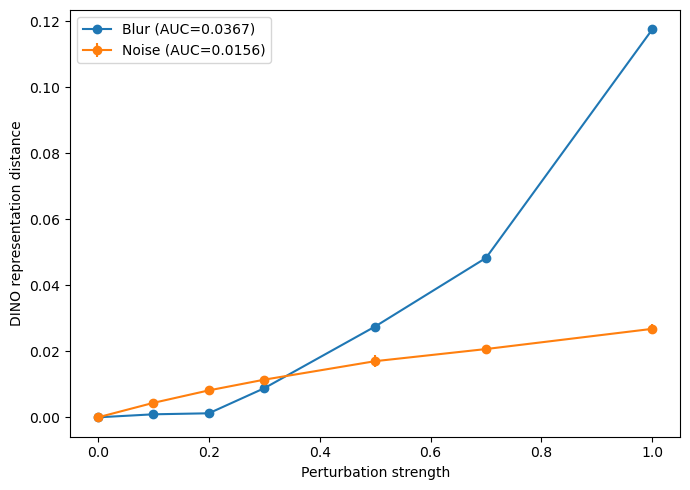}
        %\caption{Sub-fig 2}
        \label{fig:2}
    \end{subfigure}
    \hfill
    \begin{subfigure}[b]{0.22\textwidth}
        \centering
        \includegraphics[width=\textwidth]{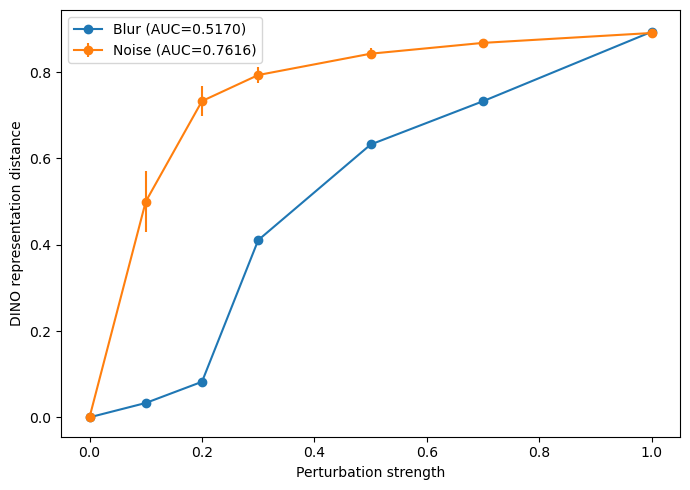}
        %\caption{Sub-fig 3}
        \label{fig:3}
    \end{subfigure}
    \hfill
    \begin{subfigure}[b]{0.22\textwidth}
        \centering
        \includegraphics[width=\textwidth]{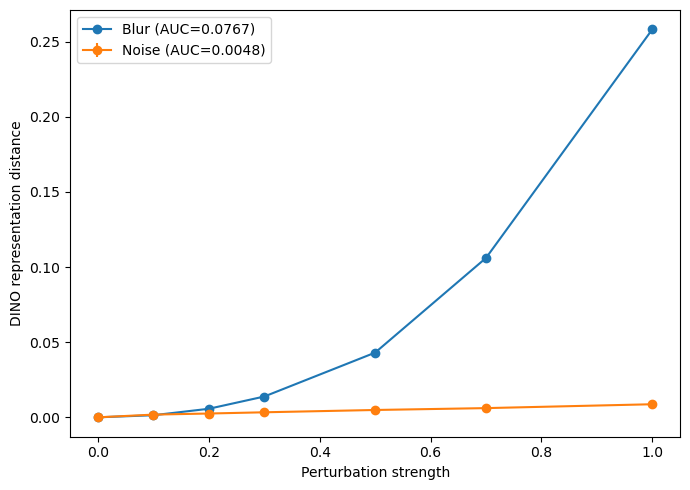}
        %\caption{Sub-fig 4}
        \label{fig:4}
    \end{subfigure}

    \vspace{0.3cm} % Adds vertical spacing between the two rows

    %%% --- ROW 2 --- %%%
    \begin{subfigure}[b]{0.22\textwidth}
        \centering
        \includegraphics[height=0.10\textheight]{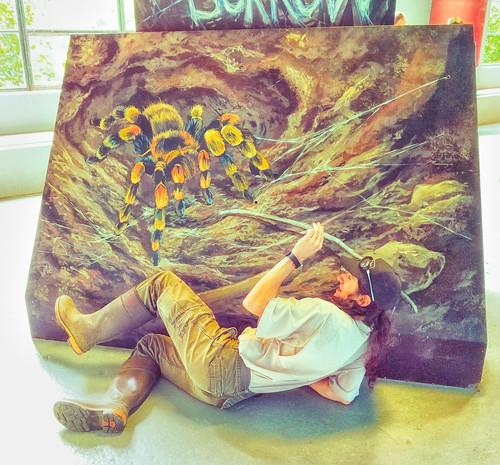}
        \caption{Highest {\B}}
        \label{fig:5}
    \end{subfigure}
    \hfill
    \begin{subfigure}[b]{0.22\textwidth}
        \centering
        \includegraphics[height=0.10\textheight]{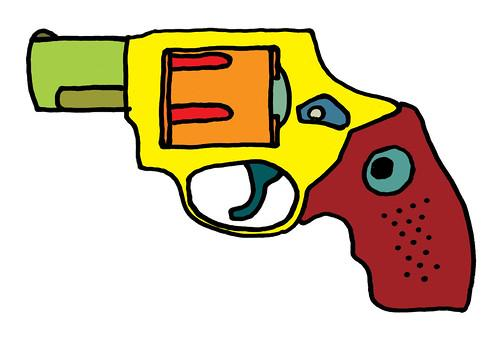}
        \caption{Lowest {\B}}
        \label{fig:6}
    \end{subfigure}
    \hfill
    \begin{subfigure}[b]{0.22\textwidth}
        \centering
        \includegraphics[width=\textwidth]{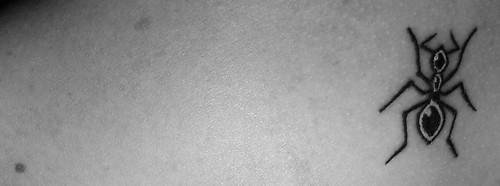}
        \caption{Highest {\N}}
        \label{fig:7}
    \end{subfigure}
    \hfill
    \begin{subfigure}[b]{0.22\textwidth}
        \centering
        \includegraphics[height=0.10\textheight]{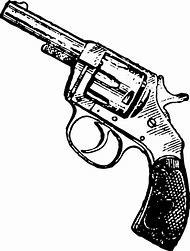}
        \caption{Lowest {\N}}
        \label{fig:8}
    \end{subfigure}

    \caption{
\textbf{Examples of extreme {\B} and {\N} sensitivity on Imagenet-R~\cite{Hendrycks_2021_CVPR}}. The bottom row shows the images with the highest and lowest, in the dataset, {\B} (a,b) and {\N} (c,d), respectively.
The top row shows the corresponding representation-distance curves obtained by progressively increasing blur and additive Gaussian noise.  The examples illustrate that the two measures capture distinct properties of an image: the image with the highest {\B} exhibits a strong change in representation as visual detail is removed, whereas the image with the lowest {\B} remains representation-stable under severe blurring. Similarly, the highest-{\N} example exhibits strong sensitivity to stochastic corruption, while the lowest-{\N} example maintains a highly stable representation despite increasing noise. 
}
\label{fig:examples}
\end{figure*}
In~\cref{fig:examples} besides highlighting the complementary nature of {\B} and {\N} as measures of representation sensitivity, also reveal different failure modes of the representation. %{\B} identifies images whose representation depends strongly on visual detail, while {\N} identifies images whose representation is highly affected by stochastic corruption. 
%The examples also make clear that low sensitivity does not necessarily mean low visual complexity.  One particularly useful observation from this figure is that low AUC should not be equated with a visually simple image. The lowest-BlurAUC example is a highly stylized drawing, while the lowest-NoiseAUC example is also visually distinctive. Thus, these scores are better described as feature stability under controlled perturbation rather than direct measures of image complexity.
\section{Experiments and Results}

\subsection{Exemplar Selection and Evaluation}

Our experimental objective is to evaluate whether the proposed image-level scores can identify a small set of effective exemplars for a visual class. Importantly, we do \emph{not} train or fine-tune any model during this evaluation. We use a pretrained representation model, such as DINO or its variants~\cite{caron2021emerging}, as a fixed feature extractor. Thus, any difference in classification performance is attributable to the choice of exemplars rather than to learning a classifier from the selected images.

For each class $c$, let $\mathcal{D}_c$ denote the pool of candidate images. Each image $x\in\mathcal{D}_c$ is assigned scores according to three complementary criteria. First, supervised prototypicality  - images closer to the class prototype, lower {\S}, are considered more prototypical. Second, images with lower {\V}, which  mostly have little clutter are visually less complex. Third, the proposed representation-sensitivity measures, lower values of {\N} and {\B} indicate greater representation stability and are therefore preferred.

For all selection criteria, scores are normalized to the range $[0,1]$, with lower values corresponding to more desirable exemplars. This normalization allows criteria with different numerical scales to be jointly considered without introducing arbitrary weighting coefficients.

We evaluate both individual criteria and their combinations. For a single criterion, the min-sorted images according to that score are selected as exemplars. For combinations of criteria, we use Pareto optimality~\cite{3326943.3326992} rather than a weighted sum. Given a set of scores $\mathbf{s}(x)$, an image $x$ dominates an image $x'$ if it is no worse than $x'$ on every criterion and strictly better on at least one. %The Pareto-optimal set therefore contains images for which no other image simultaneously provides an improvement on all the criteria. %This allows us to identify images that provide favorable trade-offs between prototypicality, visual complexity, and representation stability without assuming a particular relative importance among these properties. 
To obtain a fixed number of exemplars, we first identify the Pareto frontier within each class  we then select the images on the frontier that are closest to the ideal point $(0,0,\ldots,0)$ in the normalized score space. Specifically, for the five-exemplar setting, we rank the Pareto-optimal images according to their Euclidean distance from the ideal point,
% \begin{equation}
%     d_{\mathrm{ideal}}(x)
%     =
%     \left\|\mathbf{s}(x)\right\|_2,
% \end{equation}
and select the five images with the smallest distances. Thus, the selection favors images that jointly perform well across all criteria, while retaining the ability of the Pareto frontier to exclude images that are uniformly inferior.

For each selected exemplar $x_i$ of class $c$, we extract its feature $f(x_i)$ using the frozen representation model. For the one-exemplar setting, this feature itself serves as the class prototype. For the five-exemplar setting, we construct the class prototype by averaging the features of the selected exemplars,
% \begin{equation}
%     \mathbf{p}_c =
%     \frac{1}{K}\sum_{i=1}^{K} f(x_i),
%     \qquad K\in\{1,5\}.
% \end{equation}
Given a test image $x$, its class is predicted by nearest-prototype matching,
% \begin{equation}
%     \hat{y}(x)
%     =
%     \arg\min_c d\left(f(x),\mathbf{p}_c\right),
% \end{equation}
using euclidean distance in the  representation-space. No parameters are updated using either the selected exemplars or the test images.

We report classification accuracy as the primary measure of exemplar quality. In addition to evaluating selection within the source distribution, we test whether the selected exemplars generalize beyond the distribution from which they were selected. Specifically, exemplars
are selected from Mini-ImageNet and the resulting prototypes are evaluated on classes shared with ImageNet-A and ImageNet-R. Since the representation model and classification rule remain fixed, improvements
in accuracy in these experiments directly measure the ability of the selected exemplars to represent their class under distribution shift.

\begin{table*}
    \centering
    \resizebox{\textwidth}{!}{%
    \begin{tabular}{|c|c|c|c|c|c|c|c|c|c|c|c|}
    \hline 
    &Dataset&\multicolumn{3}{c|}{C256}&\multicolumn{2}{c|}{CUB}&\multicolumn{2}{c|}{IWoEt}&MiNi&\multicolumn{2}{c|}{OOD}\\ \hline
         &Model&dv2l  &dv2b&r34&dv2l&dv2b&dv2l&dv2b&dv2l&Imagenet-A&Imagenet-R \\ \hline
        All-NN& &99.12  & 98.87& 93.92&86.&85.74&97.68&97.45&96.61\\ \cline{1-10}
        \multirow{10}{*}{1-Exemplar}&Random &85.30  & 84.40&78.78 &67.00 &65.20 &87.16&85.76&84.53\\
        &\small{$\pm$}&\small{3.89}&\small{4.38}&\small{1.43}&\small{1.44}&\small{ 3.07}&\small{3.94}&\small{2.97}&\small{1.85}\\ \cline{2-10}
        &{\V}& 80.16 & 79.97&78.72&63.60&61.18&91.47&89.31&86.73\\ 
        &{\P} & 85.78& 85.05&83.77&63.89&62.69&85.15&84.39&85.30\\ 
        &{\S}&91.09& 86.50&84.11&67.19&62.79&95.17&93.90&89.51\\ 
        %UnSupProto&81.66& 87.58&80.53&67.05&65.19&92.86&89.45&85.77\\ 
        %UnSupPareto&86.81& 86.81&80.37&64.69&63.86&89.67&89.23&90.16\\ 
        &{\V,\S}&87.48& 87.74&83.10&65.79&62.48&94.38&93.90&90.50\\ \cline{2-10}
        
        &{\B}&82.04&81.56&80.14&65.96&64.34&89.60&89.28&83.38\\
        &{\N}&73.24&77.02&82.90&68.07&69.84&83.07&84.77&82.17\\
        &{\B,\N}&90.69&87.85&84.35&68.14&65.27&94.94&94.18&89.23\\
        &{\B,\S}&89.17&86.05&81.35&65.37&63.81&90.96&92.25&87.39\\
        &{\N,\S}&87.91&84.35&81.76&63.34&63.72&90.74&89.07&85.00\\
        &{\B,\N,\S}&91.71&87.60&84.57&68.19&65.96&94.87&93.27&90.92\\\cline{1-10}
        
        \multirow{6}{*}{5-Exemplar}&Random&96.37\ignore{1.37}& 96.22\ignore{1.19}&91.45\ignore{1.09}&81.22\ignore{0.63}&81.14\ignore{0.60}&95.44\ignore{0.68}&94.67\ignore{0.72}&94.51\ignore{0.35}
\\      &\small{$\pm$}&\small{1.37}&\small{1.19}&\small{1.09}&\small{0.63}&\small{0.60}&\small{0.68}&\small{0.72}&\small{0.35}\\ \cline{2-10}
        %UnSupPareto&95.11 & 95.67&90.37&81.60&80.96&91.74&93.40&91.15\\
        %UnSup&96.24& 94.95&92.22&80.81&81.77&92.29&93.31&91.3\\
        &{\S}&97.48& 96.86&91.60&81.52&81.07&95.3&94.3&93.46\\
        &{\V,\S}&94.74&94.23&90.98&80.12&80.43&95.03&94.39&93.22\\
         
        &{\B,\N}&96.80&95.36&91.40&82.17&81.65&96.24&93.21&94.87\\
        &{\B,\N, \S}&96.81&95.83&91.35&82.34&81.93&95.10&94.61&94.33\\
        \hline
        1-Exemplar&{\S}&&&&&&&&&87.04&95.23\\
    From&{\V, \S}&&&&&&&&&87.04&94.22\\
    MiniImagenet&{\B, \N, \S}&&&&&&&&&89.44&95.73\\ \hline
    
    \end{tabular}
    }
    \caption{
\textbf{Nearest-prototype classification using selected exemplars.}
``Random'' reports mean $\pm$ standard deviation over random
exemplar selection. F.E. for {\S}, {\N}, {\B} is the same as model for getting representation of test images.   All-NN is an reference baseline in which all training images are available for nearest-neighbor classification. In case of joint criteria,
e.g., {\V, \S}, pareto optimal frontier is used. The final three rows evaluate cross-distribution transfer: exemplars are
selected from Mini-ImageNet and the resulting prototypes are evaluated on
the shared classes of ImageNet-A and ImageNet-R. dv2l, dv2b are large, base versions of DINO, and r34 is the resnet34 model trained on ImageNet.
}
    \label{tab:main}

    % \caption{}
    
\end{table*}

\cref{tab:main} supports the view that representation stability and class
prototypicality capture complementary properties. Importantly, the
joint criterion is not simply selecting visually simple images: its
performance differs from that of $\V,\S$, demonstrating that representation sensitivity provides a distinct criterion for exemplar
selection. The cross-distribution experiment provides a more stringent evaluation. Both visual complexity and representation sensitivityprovide information beyond supervised prototypicality that is useful
for selecting exemplars that transfer across visual distributions.
% &GenIconic&&&&&&92.51&&&&\\
%     &GenWild&&&&&&92.17&&&&\\
%     &RanNoBk&&&&&&82.17\tiny{$\pm$3.12}&&&&\\
%     &{\S}NoBk&&&&&&94.94&&&&\\ \hline
% \begin{table}
%     \centering
%     \begin{tabular}{|c|c|c|c|}
%     \hline 
%          &C256$_{22}$ &IWoEt&IMGNT$_{13}$ \\ \hline
%          {\S}& 93.09&95.17&98.12\\ 
%         GenWild & 88.68 &92.17&\\ 
%         GenIconic& 89.97 &92.51&\\ 
%         PictureBook& 89.55& &97.77\\ 
%         NoBkgnd&86.82\tiny{$\pm$2.58}&82.68\tiny{$\pm$3.12}&\\
%         {\S}+NoBkgnd&93.21& &98.42\\  
%         \hline 
%         %SupParetoClean&&&&&&93.74&93.00\\ \hline

%     \end{tabular}
%     \caption{1-Exemplar results for DINOV2L model, C256$_22$ is a subset of Caltech-256, IMGNT$_{13}$ is a subset of ILSVRC-2012, for which we could find picture book template images. IWoEt is  a
% combination of Imagenette~\cite{Howard_Imagenette_2019}  and Imagewoof~\cite{Howard_Imagewoof_2019}. FLUX~\cite{labs2025flux1kontextflowmatching} model is used to generate images, wild (GenWild) and iconic (GenIconic). NoBkgnd-image editing tools are used to remove background automatically for random and for prototypical images identified by {\S}.   }
%     \label{tab:placeholder}
% \end{table}

Interestingly, visual canonicality does not necessarily translate into better performance in a pretrained representation. As shown in supplementary material table 1, images constructed to resemble iconic picture-book exemplars, generated iconic images, and automatically background-removed images do not consistently improve nearest-prototype classification over naturally occurring, class-prototypical images.
%For example, on $\mathrm{C256}_{22}$, the Sproto exemplar achieves$93.09\%$ accuracy, compared with $89.97\%$ for generated iconic images and $89.55\%$ for picture-book images.
This suggests that making an image visually simpler or more canonical does not guarantee that its representation will suppress nuisance information. Rather, the usefulness of an exemplar depends on how the pretrained representation responds to the information present in that particular image. This motivates our representation-sensitivity measures.

{
    \small
    \bibliographystyle{ieeenat_fullname}
    \bibliography{main}
}

\newpage
\clearpage
\onecolumn
\section{Supplementary Material - Picture Book for Visual Representation Models}

Some additional figures.
\begin{figure*}[!h]
\begin{subfigure}[b]{0.499\textwidth}
    %\centering
    \includegraphics[width=\linewidth]{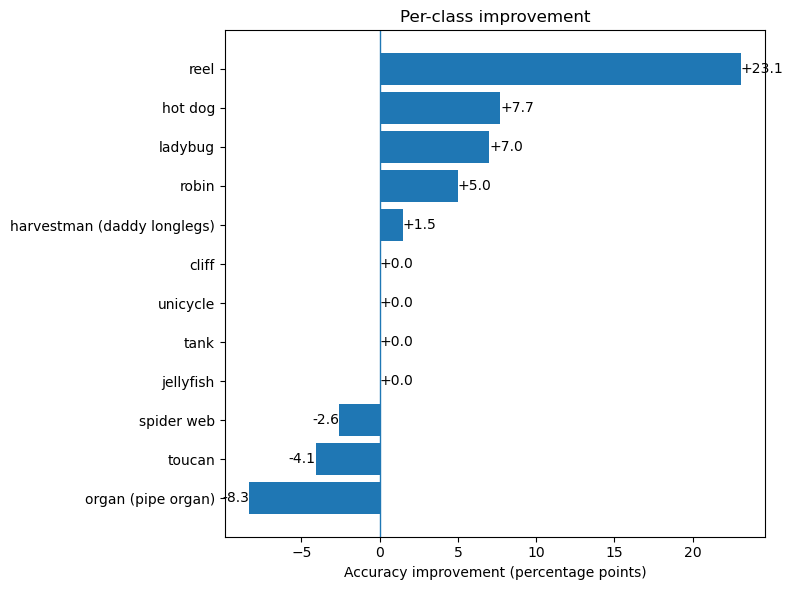}
    \caption{Low {\N}}
    %\label{fig:placeholder}
\end{subfigure}
%\hfill % Pushes line to the center
    {\color{gray}\vrule width 1pt} % The separator line (can omit \color{gray} if not using color packages)
    %\hfill % Pushes second image to the right
\begin{subfigure}[b]{0.499\textwidth}
    %\centering
    \includegraphics[width=\linewidth]{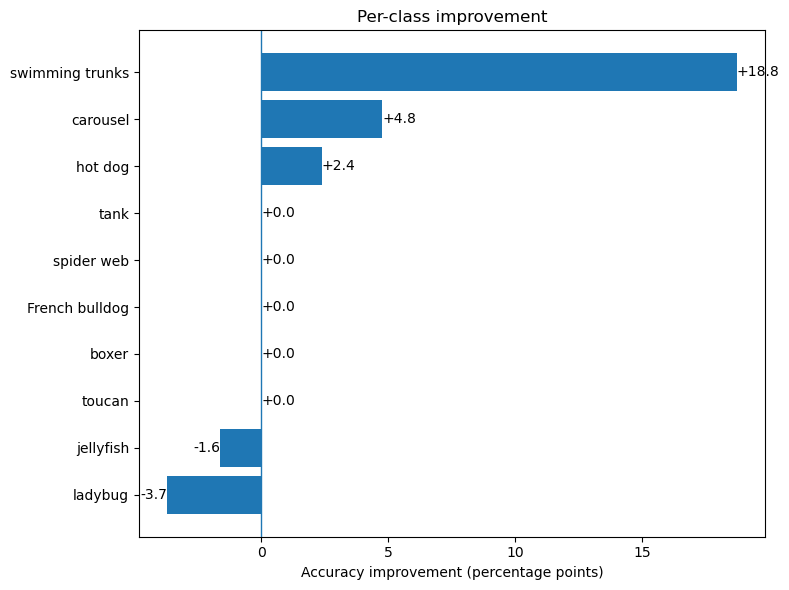}
    \caption{Low {\B}}
    %\label{fig:placeholder}
    \end{subfigure}
\caption{
\textbf{Class-wise OOD improvement from representation-aware exemplar selection}. For each class shared between Mini-ImageNet and ImageNet-A (left), Imagenet-R (right), exemplars are selected from Mini-ImageNet using either supervised prototypicality {\S} or the Pareto-optimal combination of Bauc, Nauc, and Sproto. The bars show the change in nearest-prototype classification accuracy obtained by the joint criterion relative to Sproto. Improvements are particularly pronounced for classes such as reel and swimming trunks, while some classes show little change or a decrease, indicating that representation-aware exemplar selection is class-dependent rather than uniformly beneficial.}
\begin{tabular}{|c|c|c|c|}
    \hline 
         &C256$_{22}$ &IWoEt&IMGNT$_{13}$ \\ \hline
         {\S}& 93.09&95.17&98.12\\ 
        GenWild & 88.68 &92.17&\\ 
        GenIconic& 89.97 &92.51&\\ 
        PictureBook& 89.55& &97.77\\ 
        NoBkgnd&86.82\tiny{$\pm$2.58}&82.68\tiny{$\pm$3.12}&\\
        {\S}+NoBkgnd&93.21& &98.42\\  
        \hline 
        %SupParetoClean&&&&&&93.74&93.00\\ \hline

    \end{tabular}
    \caption{\textbf{Comparison of naturally occurring, generated, and background-removed
exemplars.} We report 1-exemplar nearest-prototype accuracy using a fixed DINOv2-Large representation. {\S} selects the most prototypical natural
image, GenWild and GenIconic use images generated by FLUX, PictureBook uses human-designed picture-book exemplars, and NoBkgnd removes the
background from the selected image. The results show that visually
canonical or background-free images do not consistently improve
representation-based classification, suggesting that visual
canonicality alone does not guarantee that nuisance information has been
suppressed by the pretrained representation.   }
    \label{tab:placeholder}
\end{figure*}

\begin{figure*}[!h]
\begin{subfigure}[b]{0.499\textwidth}
    %\centering
    \includegraphics[width=\linewidth]{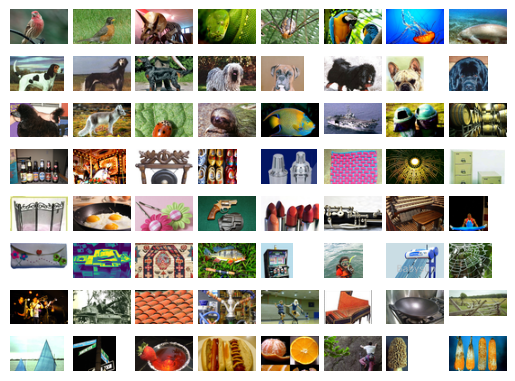}
    \caption{Low {\N}}
    %\label{fig:placeholder}
\end{subfigure}
%\hfill % Pushes line to the center
    {\color{gray}\vrule width 1pt} % The separator line (can omit \color{gray} if not using color packages)
    %\hfill % Pushes second image to the right
\begin{subfigure}[b]{0.499\textwidth}
    %\centering
    \includegraphics[width=\linewidth]{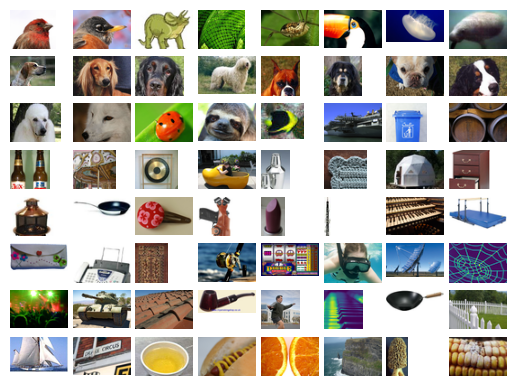}
    \caption{Low {\B}}
    %\label{fig:placeholder}
    \end{subfigure}
    %\hfill % Pushes line to the center
    %{\color{gray}\vrule width 1pt} % The separator line (can omit \color{gray} if not using color packages)
    %\hfill % Pushes second image to the right
    \vspace{0.3cm}
\begin{subfigure}[b]{0.499\textwidth}
    %\centering
    \includegraphics[width=\linewidth]{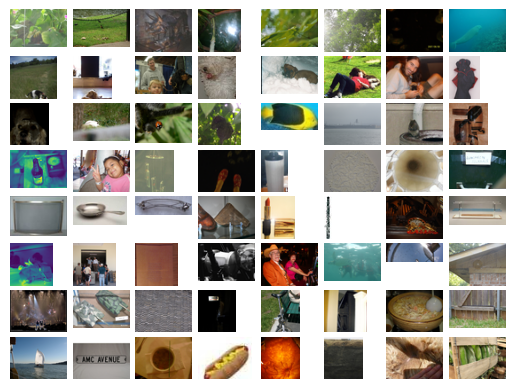}
    \caption{High {\N}}
    %\label{fig:placeholder}
    \end{subfigure}
    %\hfill % Pushes line to the center
    {\color{gray}\vrule width 1pt} % The separator line (can omit \color{gray} if not using color packages)
    %\hfill % Pushes second image to the right
\begin{subfigure}[b]{0.499\textwidth}
    %\centering
    \includegraphics[width=\linewidth]{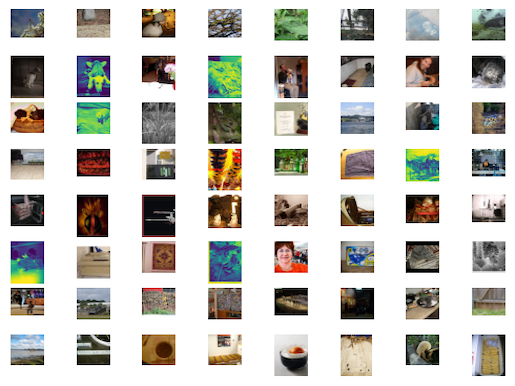}
    \caption{High {\B}}
    %\label{fig:placeholder}
    \end{subfigure}
\caption{
\textbf{Images with low and high representation sensitivity on Mini-ImageNet.}
For each class, images are ranked by their NoiseAUC ($N_{\mathrm{AUC}}$) and BlurAUC ($B_{\mathrm{AUC}}$) scores using DINOv2-Large.
Low-$N_{\mathrm{AUC}}$ images (a) tend to exhibit clear, object-centric visual content, whereas high-$N_{\mathrm{AUC}}$ images (c) more frequently contain cluttered backgrounds, unusual viewpoints, or visually ambiguous content.
In contrast, the low- and high-$B_{\mathrm{AUC}}$ examples (b,d) exhibit substantially greater visual diversity, suggesting that sensitivity to blur captures dependence on image detail rather than a simple notion of image quality or class typicality.
These qualitative differences are consistent with the correlation analysis: NoiseAUC is more closely associated with representation-space properties such as prototypicality, while BlurAUC provides a complementary measure of sensitivity to the loss of visual detail.
}
\end{figure*}

\end{document}